\pdfoutput=1
\documentclass{article}
\PassOptionsToPackage{numbers, compress}{natbib}
\usepackage[dblblindworkshop,final]{neurips_2026}
\workshoptitle{AIMO Interpretability Challenge}

\usepackage[utf8]{inputenc}
\usepackage[T1]{fontenc}
\usepackage{hyperref}
\usepackage{url}
\usepackage{booktabs}
\usepackage{amsfonts}
\usepackage{amssymb}
\usepackage{amsmath}
\usepackage{microtype}
\usepackage{xcolor}
\usepackage{graphicx}

\title{A Self-versus-Peer Test of Pre-generation Probes\\in the AIMO Interpretability Challenge}

\author{%
  Seungjae Ryan Lee\\
  Independent\\
  \texttt{ry@nlee.ai}
}

\begin{document}

\maketitle

\begin{abstract}
The AIMO Interpretability Challenge~\citep{aimo2026} asks whether a model's internal mechanisms can distinguish robust from spurious reasoning.
Its robustness labels are built by comparing the judged model's accuracy on each problem with its accuracy on the problem's perturbed variants.
We test whether the judged model's pre-generation hidden states encode information about its own correctness that other models' states lack.
We show that what predicts the judged model's correctness is largely shared across models' representations rather than privileged to the judged model.
This holds whether probes are trained on 6,400 problems or on as few as 10, about as many labels as the challenge releases per model.
For predicting correctness before generation, a probe on the judged model's own hidden states therefore offers only a small advantage over the same probe on a peer model's states.
We also build the challenge's robustness label ourselves from mild perturbations for one Small-track model, finding that the share of problems it marks non-robust is consistent with sampling noise in the accuracy estimates.
\end{abstract}

\section{Introduction}

The AIMO Interpretability Challenge~\citep{aimo2026} asks whether a model's internal mechanisms can distinguish robust from spurious reasoning.
Its task is to predict whether the model answers the problem robustly for each problem--model pair.
Robustness is measured by how much the model's accuracy drops from the original problem to perturbed variants that leave the problem's deductive chain unchanged~\citep{aimowebsite}.
In the released training labels, a worst-case drop of at most 0.10 marks a pair robust, while a drop of at least 0.25 marks a pair non-robust.
Such a label measures robustness only if each variant preserves the problem's answer and the drop is larger than sampling noise.
The Small track specifically evaluates four open reasoning models, Qwen3.5-4B~\citep{qwen2026}, Skywork-OR1-Math-7B~\citep{skywork2025}, Olmo-3-7B-Think~\citep{olmo2025} and DeepSeek-R1-0528-Qwen3-8B~\citep{deepseek2025}.

To predict a model's robustness, we study \emph{pre-generation probes}~\citep{failures2026}, which read the hidden state at the final prompt token before any reasoning is generated.
The challenge's starter kit includes such a probe as its baseline.
For such a probe to show something about the judged model's own mechanisms, the model's representation must carry information that a peer model's does not, which we call \emph{privileged}.
Otherwise, the probe may capture a property of the problem shared by all models, such as difficulty.
Our contributions are:
\begin{itemize}
\item \textbf{A self-versus-peer test in the challenge setting} (Section~\ref{sec:readers}) on reasoning models and their RL-trained descendants.
\item \textbf{An audit of the challenge's labels} (Section~\ref{sec:labels}) that checks whether the released variants preserve the answer and tests released and constructed labels against sampling noise.
\item \textbf{Diagnostics for both probes and labels}, released as scripts in the supplementary material.
\end{itemize}

\section{Related work}
\label{sec:related}
\textbf{Privileged self-knowledge.}
Probes on a language model's hidden states predict whether its statements are true~\citep{azaria2023}, detect its errors~\citep{orgad2025} and, before generation, predict whether it will solve a mathematics or coding problem~\citep{failures2026}.
Whether this information is privileged is contested.
\citet{binder2025} find that a model fine-tuned to predict its own behaviour outperforms a second model fine-tuned on the first model's behaviour, whereas \citet{song2025} find no evidence of privileged self-access in models' metalinguistic judgements.
Behaviourally, \citet{xiao2025} find that a model predicts its own correctness no better than an unrelated model.
Closest to our setting, \citet{ashuach2026} report that in mathematics, probes on a model's own representations predict its correctness no better than probes on peers' representations, although they find a self-advantage for factual knowledge.
We extend their mathematics result to reasoning models and to probes trained on as few as 10 problems.
A finding of no advantage is informative only if the test could have detected one, so we also show that our test detects a small self-advantage when one is injected.

\textbf{Validity of probes and labels.}
\citet{hewitt2019} propose reading a probe's accuracy relative to a control task.
\citet{gururangan2018} show that natural language inference labels can be predicted from the hypothesis alone, and \citet{northcutt2021} find that widely used test sets contain label errors, and that some model rankings would reverse if the share of mislabeled test examples rose by a few percent.
Our self-versus-peer test applies the first idea by using the same probe on a peer model's representation as the control.
Our label audit applies the other two ideas, testing whether problem length alone predicts the labels (Appendix~\ref{app:audit}) and whether each released variant preserves the original answer.

\section{Experiments}
\label{sec:experiments}

\subsection{Is correctness information privileged?}
\label{sec:readers}

Information about a model's correctness is \emph{privileged} if the model's own representation carries it while a peer model's does not.
A probe on the model's own representation should then predict its correctness better than the same probe on a peer's.
We test this on two model lineages.

\textbf{Setup.}
Testing for a small self-advantage requires each model's correctness on thousands of problems.
We use two public datasets of RL training problems that record how often the parents of two Small-track checkpoints solve each problem.
Ai2's Dolci-Think completions~\citep{olmo2025} cover Olmo-3-7B-Think's parent Olmo-3-7B-Think-DPO, and Skywork-OR1-RL-Data~\citep{skywork2025} covers Skywork-OR1-Math-7B's parent DeepSeek-R1-Distill-Qwen-7B~\citep{deepseek2025}.
The test uses 8,000 math problems that appear in both datasets.

We define a model's \emph{solve rate} on a problem as the smoothed log-odds of its correct samples, and its \emph{predicted solve rate} as a regression prediction of this solve rate from the solve rates of the other lineage's models on the same problem (see Appendix~\ref{app:sk} for the formula, the regression and the datasets' sample counts).
A model's \emph{target} is its solve rate minus its predicted solve rate, which removes the difficulty the problem has for both lineages and leaves its \emph{model-specific correctness}.
The \emph{Olmo target} uses the DPO model and the \emph{R1 target} the 7B model, so a problem that the R1 models rarely solve but the DPO model often does has a high Olmo target.

\begin{table}[t]
\centering
\caption{Spearman $\rho$ between each probe's out-of-fold prediction and each lineage's target (8,000 problems, intervals $\approx \pm 0.02$). Bold denotes the lineage's own Small checkpoint.}
\label{tab:readers}
\small
\begin{tabular}{lcc}
\toprule
Representation (final prompt token) & Olmo target & R1 target \\
\midrule
\multicolumn{3}{l}{\emph{Olmo lineage}} \\
Olmo-3-7B-Think-DPO (target's model) & 0.350 & 0.307 \\
Olmo-3-7B-Think (Small) & \textbf{0.352} & 0.302 \\
Olmo-3-7B base (no reasoning training, bare text) & 0.343 & 0.281 \\
\midrule
\multicolumn{3}{l}{\emph{R1 lineage}} \\
DeepSeek-R1-Distill-Qwen-7B (target's model) & 0.348 & 0.316 \\
Skywork-OR1-Math-7B (Small) & 0.346 & \textbf{0.314} \\
DeepSeek-R1-Distill-Llama-8B (R1 data, Llama base) & 0.331 & 0.294 \\
\midrule
\multicolumn{3}{l}{\emph{Other Small-track checkpoints}} \\
DeepSeek-R1-0528-Qwen3-8B & 0.357 & 0.297 \\
Qwen3.5-4B & 0.350 & 0.323 \\
\midrule
\multicolumn{3}{l}{\emph{Text baselines}} \\
Sentence encoder (bge-base-en-v1.5) & 0.215 & 0.195 \\
TF-IDF on the problem text & 0.206 & 0.191 \\
\bottomrule
\end{tabular}
\end{table}

As in \citet{ashuach2026}, we take a model's hidden states at the final prompt token as its representation of the problem.
On each representation, we fit a ridge regression probe for each target and score it by the Spearman correlation between its predictions and the target on held-out problems, using five-fold cross-validation (see Appendix~\ref{app:sk} for the layers and the ridge penalty).
To measure how much of each target the problem's wording alone predicts, we apply the same probe to two \emph{text baselines}: TF-IDF features and sentence-encoder embeddings (bge-base-en-v1.5~\citep{bge2024}) of the problem text.

Because the challenge evaluates the Small-track checkpoints, the test compares two probes on each lineage's target: the \emph{self} probe reads that lineage's Small-track checkpoint, and the \emph{cross} probe reads the other lineage's.
We write $\Delta\rho = \rho_{\text{self}} - \rho_{\text{cross}}$ for the difference in their Spearman correlations with the target, analogous to the premium gap of \citet{ashuach2026}, which compares a self-probe with the best peer probe.

We compute a 95\% interval for each $\Delta\rho$ by a paired bootstrap which resamples the problems and recomputes both probes' correlations.
An interval above 0 means a self-advantage is detected, but an interval that includes 0 shows only that no advantage was detected, not that none exists.
To show that any difference is small, we use an equivalence test~\citep{lakens2017}, which checks whether the interval lies within a fixed margin.
The test supports a self-advantage if $\Delta\rho$ is at least 0.05 with its interval above 0, and equivalence if the interval lies within the \emph{equivalence margin} of $\pm 0.03$, at which the planted signal below shows the test has power.
We fixed both thresholds before the first test.

\textbf{Correctness information is largely shared across models.}
Every representation predicts both targets with Spearman correlations of 0.28--0.36, well above both text baselines (Table~\ref{tab:readers}).
This includes Qwen3.5-4B and DeepSeek-R1-0528-Qwen3-8B, which belong to neither lineage.
We conclude that what predicts a model's correctness is available in any of these models' representations.

Predicting a model's correctness also requires neither reasoning training nor the model's training data.
Olmo-3-7B is the Olmo lineage's base model without reasoning training, yet its correlations match the reasoning models' on the Olmo target and fall slightly below theirs on the R1 target (Table~\ref{tab:readers}).
Reasoning training therefore adds little to what a representation carries about correctness.
DeepSeek-R1-Distill-Llama-8B is distilled on the same data as the R1 target's model, yet its correlation with the R1 target is no higher than Olmo-3-7B-Think's (Table~\ref{tab:readers}).
Sharing the training data of the R1 target's model therefore gives no advantage in predicting that model's correctness.

To measure how much the judged model's own representation adds to this shared information, we compute the self probe's correlation with a lineage's target minus the cross probe's ($\Delta\rho$).
On all 8,000 problems, $\Delta\rho$ is 0.006 on the Olmo target and 0.013 on the R1 target, and both intervals lie within the equivalence margin (Table~\ref{tab:controls}).
The test therefore supports equivalence on both targets.
The targets use the parents' solve rates rather than the checkpoints' own, so we also run the test with the parents as the self and cross representations, which gives the same conclusion with $\Delta\rho$ of 0.002 and 0.009.
No alternative design of the test in Appendix~\ref{app:sk} supports a self-advantage (Table~\ref{tab:controls}).
A probe on the judged model's states that predicts its correctness therefore does so mostly from information that peer models' states also carry.

\textbf{The construction of the targets does not explain the probes' correlations.}
Each target is the difference between a model's solve rate and its predicted solve rate.
Since the predicted solve rate is computed from the other lineage's solve rates estimated from few samples per problem, the prediction contains sampling noise.
The problem's difficulty cannot be separated from this noise, so subtracting the prediction removes only part of the difficulty the problem has for both lineages.
Thus the target contains some residual difficulty that any probe could predict.

To test whether this leftover difficulty explains the probes' correlations with the targets, we simulate targets that contain nothing else.
We estimate one shared difficulty per problem from the solve rates of all five models in the two datasets.
For each model, we fit its chance of success as a function of difficulty and redraw its samples from this chance (see Appendix~\ref{app:sk} for the simulation).
Probes reach near-zero correlations on these simulated targets, against $\approx 0.3$ on the actual targets.
Residual difficulty therefore cannot produce the probes' correlations.

The two lineages' solve rates also come from separately produced datasets.
A target could therefore contain differences between the datasets that any probe could predict.
Removing source dataset and answer type from the targets, together with problem and answer length, leaves at least three quarters of the probes' correlations (Appendix~\ref{app:sk}).

\textbf{The self-advantage stays small with few training labels.}
In the preceding experiment, each probe is trained on the 6,400 problems outside its held-out fold.
A probe trained on 6,400 labels may learn the target equally well from any rich representation, so a self-advantage could appear only with few labels.
To match the challenge dataset with only 9--12 training labels per Small-track checkpoint, we repeat the test with probes trained on as few as 10 problems.
Appendix~\ref{app:sk} describes how these training problems are drawn.

\begin{figure}[t]
\centering
\includegraphics[width=\linewidth]{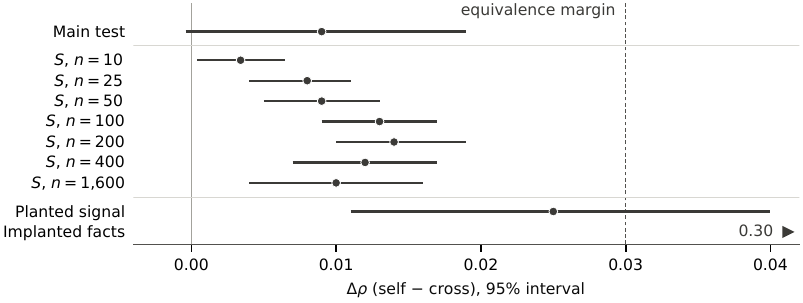}
\caption{$\Delta\rho$ averaged over the two lineages' targets with 95\% intervals. The equivalence margin (0.03) is marked with a dashed line. The main test uses all 8,000 problems, and $S$ uses probes trained on $n$ problems. The implanted-facts row uses only the Olmo target.}
\label{fig:forest}
\end{figure}

With few labels, Olmo-3-7B-Think's representation is easier to learn from on both targets, which can be mistaken for a self-advantage on the Olmo target (Table~\ref{tab:figure1}).
To mitigate this bias, we borrow from \citet{binder2025} the idea of comparing a model pair in both directions.
We define a statistic $S$ as the mean of the two lineages' $\Delta\rho$, in which a difference between the two representations that is the same on both targets cancels out.
$S$ is at most 0.014 at every training size from 10 to 1,600 problems, and every interval lies above 0 and below the equivalence margin (Figure~\ref{fig:forest}).
The judged model's own representation therefore carries a small but detectable self-advantage, even with as few labels as the challenge releases.

\textbf{\boldmath$\Delta\rho$ detects a self-advantage as small as 0.025.}
To validate that the test would have found a self-advantage if one had existed, we conduct two additional experiments.
First, we simulate a self-advantage by adding to each target a small random signal that only the self model's representation can predict, giving the self probe a calculable advantage.
The test detects an advantage as small as $\Delta\rho \approx 0.025$ in all ten replicates, with every interval lying above 0 and extending past the margin.
Appendix~\ref{app:sk} describes how the signal is planted.
We also create a genuine self-advantage by fine-tuning Olmo-3-7B-Think with a LoRA adapter~\citep{hu2022lora} on 1,000 of 2,000 invented facts.
The adapted model answers questions about most of the taught facts and none of the untaught ones, while Skywork answers neither.
The test detects this advantage with $\Delta\rho = 0.30$ $[0.25, 0.34]$.
Before fine-tuning, a probe on Olmo-3-7B-Think and the text baselines predict the adapted model's correctness equally well.
The advantage therefore comes from the taught facts.

\subsection{Do the released labels measure robustness?}
\label{sec:labels}

A label is a reliable measure of a model's robustness only if (1) its perturbed variants preserve the problem's answer and (2) a non-robust label's accuracy drop exceeds sampling noise.
We check (1) on the variants the organizers release, and (2) on the released validation labels and on a label we construct ourselves.
The challenge scores probes against such labels on a hidden board, so we also ask how well this board can evaluate a probe.

\textbf{The released frontier-model variants preserve the answer.}
A problem's perturbed variant that does not preserve the original answer lowers the model's accuracy even when the model reasons robustly.
The challenge's training labels are computed from unreleased variants, so we cannot check whether these variants preserve the answer.
Instead, we use the organizers' separately released frontier-model sample which includes variant texts.
However, this sample includes only variants that lowered a model's accuracy and thus overrepresents variants that do not preserve the answer.
Therefore, finding few of them would indicate that they are rare among all variants written for its problems.

We asked two Claude agents to act as raters and judge independently whether each variant in the sample preserves the original answer.
The raters saw the original problem and the variant, but neither the accuracies nor the labels.
Excluding a type the organizers wrote to be unsolvable, the raters judge that 99\% of the sample's variants preserve the original answer (see Appendix~\ref{app:audit} for the counts).

\textbf{Most non-robust validation labels on answer-preserving variants exceed sampling noise.}
A non-robust label on answer-preserving variants must also show an accuracy drop beyond sampling noise.
The training labels give only the largest accuracy drop behind each label without the sample counts this test needs.
We therefore use the separately released validation sample, which gives these counts and whose variants all appear in the frontier-model sample.
Of its 19 non-robust labels, we remove the 10 whose variants the organizers' experts wrote to be unsolvable.
After Holm correction, 6 of the remaining 9 labels show accuracy drops beyond sampling noise (see Appendix~\ref{app:audit} for the test).

These 9 labels all belong to frontier models, so we also test a label for a Small-track model.
We build the challenge's label for Skywork-OR1-Math-7B by perturbing each of 150 problems from its own RL training data with a typo, a rephrasing and a distractor (see Appendix~\ref{app:audit} for the construction).
Because sampling noise alone makes some problems look non-robust, we compare the non-robust share with a noise null that resamples every answer from the problem's estimated accuracy.

Unlike the validation labels, our label's non-robust share does not exceed sampling noise (see Figure~\ref{fig:labels} in Appendix~\ref{app:audit}).
This result does not show that the model is robust, however, because sampling noise alone can raise the non-robust share by up to seven problems.
With seven more truly non-robust problems, the share would on average equal the null's upper bound, so the test would detect them only about half the time.

\textbf{The hidden board is a weak test of a probe.}
Our scored entry (Appendix~\ref{app:entry}) fits per-checkpoint logistic heads on 9--12 labelled rows each and scores 11 of the board's 14 items against 7/14 for a constant ``robust'' entry and for majority-class and intercept-only entries.
However, this four-point lead is not significant.
An exact McNemar test needs each entry's per-item results, but Codabench reports only totals.
We therefore assume the case most favourable to our entry, in which every item the two entries score differently favours ours.
Even then, the test gives $p = 0.125$.
The score is also optimistically selected, as the best of the ten Small-track submissions that were scored, which ranged from 5 to 11.
Indeed, on the organizers' final held-out test set~\citep{stefanik2027aimointerpfindings}, the entry drops from 78.6\% balanced accuracy on the class-balanced 14-item board to 64.2\% and ranks 22nd of 40 entries.
A 14-item board therefore cannot show whether the entry's hidden-state input matters.

\section{Conclusion}
\label{sec:lessons}

This report examined whether a pre-generation probe in the AIMO Interpretability Challenge gains from the judged model's own hidden states.
Because the challenge's robustness labels are built from the model's accuracy, we used the model's correctness as the probes' target.
Our self-versus-peer test shows that every 4--8B model representation we tested predicts each lineage's model-specific correctness comparably.
The judged model's own representation improves on a peer's by only $\Delta\rho \approx 0.01$, although the same test detects planted and implanted advantages.
For predicting correctness before generation, a probe on the judged model's own hidden states therefore offers only a small advantage over the same probe on a peer model's states.
Our label audit shows that the released frontier-model variants preserve the answer.
Most non-robust validation labels on these variants also reflect accuracy drops beyond sampling noise.
By contrast, a label we construct for a Small-track model marks no more problems non-robust than sampling noise alone would.
To support future work, we release four diagnostics as scripts: a peer-representation control, length and difficulty baselines, a blind answer-preservation audit, and a selection-aware noise null.

\section*{Limitations}
\textbf{Scope of the self-versus-peer test.}
The test's targets are the two lineages' solve rates on RL training problems, so its implications for robustness probes are inferred rather than measured.
Running the test directly on the label we construct for Skywork-OR1-Math-7B in Section~\ref{sec:labels}, we find no advantage for its own states in either draw (Table~\ref{tab:controls}).
However, this direct test is too imprecise to show whether a model's own states help predict its robustness labels.
With only 150 problems, its intervals span about $\pm 0.13$, against $\pm 0.014$ on the 8,000 problems of Section~\ref{sec:readers}.
The challenge's 9--12 released labels per Small-track checkpoint are too few to make it more precise.
In the few-label test of Section~\ref{sec:readers}, equivalence also does not show that the self-advantage is small relative to what the probes predict.
At 10 training problems, every probe's Spearman correlation is only 0.04--0.06, while the equivalence margin stays at the 0.03 used with the full training set.

\textbf{Representations before generation.}
The test reads each model only at the final prompt token before any reasoning is generated.
A model's own representation may carry privileged information later in its reasoning trace.

\textbf{Models, data and checks.}
The models we compare are less diverse than their number suggests because four of the seven reasoning-model representations in Table~\ref{tab:readers} are Qwen-based.
The base model's comparison with the reasoning models is also inexact because Olmo-3-7B received bare text rather than a chat template.
Part of each target may reflect how its dataset was generated rather than the model because the two datasets in Section~\ref{sec:readers} sampled the two lineages with different numbers of samples and generation settings.
The shared-difficulty simulation in Section~\ref{sec:readers} assumes a single shared factor with a logistic link, so it does not exclude richer structure shared across models.
The self-advantage we plant in Section~\ref{sec:readers} lies along a single direction, which is the easiest case for a ridge probe.
A self-advantage spread over many directions or a nonlinear one could be harder to detect.
The self-advantage we implant in Section~\ref{sec:readers} comes from fine-tuning on short invented facts.
Naturally acquired privileged information may be encoded more weakly.
Finally, in two alternative designs of the test in Appendix~\ref{app:sk}, an upper bound lies just outside the equivalence margin: on the R1 target when length is also removed from the targets, and for the parent checkpoints under the nonlinear probe.

\textbf{Label audit.}
The variants behind the Small-track training labels are not released, so our audit cannot check them.
The audit covers only the frontier-model variants in the organizers' sample.
Because these are the variants that lowered accuracy, the audit likely overstates the share of variants that do not preserve the answer.
The answer-preservation ratings come from two Claude agents, which may share biases that their agreement cannot reveal.
The constructed label in Section~\ref{sec:labels} covers one checkpoint, on its own training problems with mild perturbations.
In its first draw, 269 of the 4,800 samples (5.6\%) reached the 16,384-token cap.
We therefore drew all problems again at a 98,304-token cap and report this second draw.

\section*{AI Usage Statement}
The authors used Claude agents to search the literature and ideate research questions.
The authors set the research goal and chose the report's question among candidates.
Under the authors' guidance, Claude coding agents wrote the analysis code and tests, ran the experiments, and drafted this report.
The authors reviewed all AI-assisted work and take full responsibility for the content of this report.

Separate fresh Claude agents served as the blind validity raters of Section~\ref{sec:labels} and as simulated reviewers of drafts.
The authors reviewed a sample of the rated variants themselves without AI assistance.
Qwen3.5-4B wrote the rephrasing and distractor perturbations of Appendix~\ref{app:audit}.

\bibliographystyle{plainnat}
\bibliography{refs}

\appendix

\section{Details of the self-versus-peer test}
\label{app:sk}
\textbf{Datasets and targets.} We match problems across the Dolci-Think completions and Skywork-OR1-RL-Data by their text.
Before matching, we lower-case each text, remove a trailing answer-format instruction and keep only its letters and digits.
We then match on the first 150 characters and keep only texts of at least 60 characters that occur once in each dataset.
We exclude the matched problems whose source dataset is OMEGA~\citep{omega2025}, which generates its problems from templates.
The 8,000 problems are drawn at random from the remaining problems on which at least one of Olmo-3-7B-Think-DPO and DeepSeek-R1-Distill-Qwen-7B has both correct and incorrect samples.
Table~\ref{tab:assets} gives the Hugging Face repository and revision of each dataset and model.

\begin{table}[h]
\centering
\caption{Hugging Face repositories and revisions of the two datasets and of the models whose representations Table~\ref{tab:readers} reports. Olmo-3-7B in the text is \texttt{allenai/Olmo-3-1025-7B}.}
\label{tab:assets}
\footnotesize
\begin{tabular}{ll}
\toprule
Repository & Revision \\
\midrule
\multicolumn{2}{l}{\emph{Datasets}} \\
\texttt{allenai/Dolci-Think-RL-7B-Completions-DPO} & \texttt{c84f92b92e6e9b7ea177c49e6b01107d27c5b314} \\
\texttt{allenai/Dolci-Think-RL-7B-Completions-SFT} & \texttt{0813964d5d113d4d3c177f91451efca7bee12af6} \\
\texttt{Skywork/Skywork-OR1-RL-Data} & \texttt{1cdedc52e0e2db85fdf252f9be682e63a5a38c33} \\
\midrule
\multicolumn{2}{l}{\emph{Models}} \\
\texttt{allenai/Olmo-3-7B-Think-DPO} & \texttt{7b18bf927b430ff06376fdfa5610eb3b1b6a5c38} \\
\texttt{allenai/Olmo-3-7B-Think} & \texttt{d97e442d7cc678210054dbcc9b440894d62c89a4} \\
\texttt{allenai/Olmo-3-1025-7B} & \texttt{a81bae42db3975be1671e27b9c9a56da1a9f980f} \\
\texttt{deepseek-ai/DeepSeek-R1-Distill-Qwen-7B} & \texttt{916b56a44061fd5cd7d6a8fb632557ed4f724f60} \\
\texttt{Skywork/Skywork-OR1-Math-7B} & \texttt{fcef970f1d10682f13c182b280146a194ed57d1e} \\
\texttt{deepseek-ai/DeepSeek-R1-Distill-Llama-8B} & \texttt{6a6f4aa4197940add57724a7707d069478df56b1} \\
\texttt{deepseek-ai/DeepSeek-R1-0528-Qwen3-8B} & \texttt{6e8885a6ff5c1dc5201574c8fd700323f23c25fa} \\
\texttt{Qwen/Qwen3.5-4B} & \texttt{851bf6e806efd8d0a36b00ddf55e13ccb7b8cd0a} \\
\texttt{BAAI/bge-base-en-v1.5} & \texttt{a5beb1e3e68b9ab74eb54cfd186867f64f240e1a} \\
\bottomrule
\end{tabular}
\end{table}

The Dolci-Think completions give 8 sampled answers for 82\% of problems and 6 or 7 for the rest.
Skywork-OR1-RL-Data gives each model a difficulty score from 0 to 16 on each problem, computed from 16 samples~\citep{skywork2025}.
Because a higher score means a harder problem, we take the model's number of correct samples as 16 minus this score.
We define the solve rate of a model with $k$ of $n$ samples correct on a problem as $\operatorname{logit}\big((k + 0.5)/(n + 1)\big)$.
This is the log-odds of the posterior mean under a Jeffreys prior, and unlike the raw log-odds it stays finite at $k = 0$ and $k = n$.
We predict each solve rate with a monotone gradient-boosted regression on the other lineage's solve rates.
The regression is fitted within each training fold of the cross-validation.
The Olmo target's regression uses DeepSeek-R1-Distill-Qwen-1.5B, -7B and -32B, and the R1 target's uses Olmo-3-7B-Think-SFT and -DPO.

A small $\Delta\rho$ could also arise if every probe were already near the highest correlation the targets allow.
Sampling noise in a target cannot be predicted, so the targets' split-half reliability~\citep{spearman1910,brown1910} of 0.75 caps any probe's correlation at $\rho \approx \sqrt{0.75} \approx 0.87$~\citep{spearman1904}.
The probes' correlations of 0.28--0.36 are far below 0.87, so the cap does not explain the small $\Delta\rho$.
To estimate the reliability, we split each model's samples on each problem into two random halves and build both targets from each half.
The reliability is the correlation between the two halves' targets, scaled up to the full number of samples by the Spearman--Brown formula.
We report its median over 20 random splits.

Both datasets hold RL training problems, so the Small-track checkpoints may have been trained on some of the 8,000 problems.
Such training would add information about these problems to the checkpoint's own representation.
It could therefore favour a self-advantage, but it cannot explain why the self-advantage is small.

\textbf{Representations and probes.} Each representation concatenates two hidden states at the final prompt token: the output of the model's middle block, and the last block's output after the model's final normalization.
The middle block is 14 of 28 for DeepSeek-R1-Distill-Qwen-7B and Skywork-OR1-Math-7B, 18 of 36 for DeepSeek-R1-0528-Qwen3-8B, and 16 of 32 for the other models.
Each reasoning model receives the problem in its own chat template.
Olmo-3-7B is a base model without a chat template, so it receives the bare problem text.

Each probe first scales every feature to zero mean and unit variance on the training problems of its fold.
TF-IDF features are scaled without centering, so that they stay sparse.
The ridge penalty is selected from 13 log-spaced values between 0.1 and $10^5$ by its leave-one-out squared error on these training problems.
With all 6,400 training problems of a fold, the penalty with the lowest error was $10^4$ or $10^{4.5}$ for every reasoning model.
For TF-IDF on word 1--2-grams, it was $10^{4.5}$ on the Olmo target and $10^5$ on the R1 target.
Because $10^5$ is the largest value in the grid, we repeated the selection on a grid extended to $10^7$ and obtained the same values.

\textbf{Alternative designs of the test.} To test whether the small $\Delta\rho$ depends on how we designed the test, each alternative design in Table~\ref{tab:controls} changes one choice.
The targets use the parents' solve rates, so one design uses the parents as the self and cross representations.
The Dolci-Think completions have fewer samples per problem than Skywork-OR1-RL-Data, so the Olmo lineage's solve rates carry more sampling noise.
To give both lineages similar sample counts, one design keeps a random 8 of each R1 model's 16 samples.
Because the two datasets were produced separately, a target can also partly reflect its dataset's sources, answer types and lengths.
One design therefore removes source dataset and answer type from the targets, and another removes length as well (described under \emph{Source dataset and answer type} below).
Another design replaces the ridge probe with the nonlinear probe of the next paragraph.
The last design runs the test on Skywork-OR1-Math-7B's own robustness label from Section~\ref{sec:labels} instead of a correctness target.
It uses all 150 problems including the 11 whose perturbations the raters did not judge answer-preserving, and both draws of the label.

No alternative design supports a self-advantage.
On the correctness targets, $\Delta\rho$ is at most 0.018, and every interval but two lies within the equivalence margin.
The exceptions are the R1 target with length also removed whose upper bound is 0.034 and the parents under the nonlinear probe whose upper bound is 0.035.
With source dataset and answer type removed, the test detects a small self-advantage of 0.014 on the Olmo target, whose interval lies above 0.
On Skywork-OR1-Math-7B's own robustness label, neither draw's interval lies above 0.
In the second draw, Olmo-3-7B-Think's states predict the label better than Skywork-OR1-Math-7B's own.

\begin{table}[h]
\centering
\caption{$\Delta\rho$ in each design of the test with 95\% intervals.}
\label{tab:controls}
\small
\begin{tabular}{lcc}
\toprule
Design of the test & Olmo target & R1 target \\
\midrule
Main test & $0.006\ [-0.009, 0.020]$ & $0.013\ [-0.001, 0.027]$ \\
Parents instead of Small checkpoints & $0.002\ [-0.012, 0.016]$ & $0.009\ [-0.005, 0.023]$ \\
R1 counts thinned to 8 per problem & $0.007\ [-0.008, 0.021]$ & $0.003\ [-0.012, 0.017]$ \\
Source dataset and answer type removed & $0.014\ [0.001, 0.026]$ & $0.012\ [-0.002, 0.026]$ \\
Source, answer type and length removed & $0.012\ [-0.001, 0.026]$ & $0.018\ [0.000, 0.034]$ \\
Nonlinear probe (MLP, 1,024 components) & $0.013\ [-0.002, 0.029]$ & $-0.001\ [-0.017, 0.014]$ \\
Own robustness label, first draw & -- & $0.075\ [-0.061, 0.214]$ \\
Own robustness label, second draw & -- & $-0.217\ [-0.339, -0.098]$ \\
\bottomrule
\end{tabular}
\end{table}

\textbf{Nonlinear probe.} A ridge probe can use only linear functions of a representation, so one alternative design uses a nonlinear probe.
Each representation is standardized and reduced to 1,024 principal components fitted within each training fold.
This probe is an MLP with one hidden layer of 512 ReLU units, trained on these components with Adam and early stopping.
Its L2 penalty is selected from $\{100, 300, 1{,}000, 3{,}000, 10{,}000\}$ by its squared error in a 3-fold cross-validation within the training fold.
In most folds, the penalty with the lowest error is 300 or 1,000.
For every reasoning model, the MLP's correlations with the targets exceed those of a ridge probe on the same components by 0.017--0.041.
The MLP is therefore a stronger probe, and for the Small-track checkpoints it still supports equivalence on both targets (Table~\ref{tab:controls}).
As Section~\ref{sec:readers} does for the ridge probe, we also run this probe with the parents as the self and cross representations.
$\Delta\rho$ is then $0.018\ [0.002, 0.035]$ on the Olmo target and $-0.006\ [-0.022, 0.010]$ on the R1 target.
On the Olmo target, the interval lies above 0, so this probe detects a small self-advantage for the parents.
However, this advantage is below the 0.05 that the test requires to support a self-advantage.
Its upper bound also lies just outside the equivalence margin, so the test supports neither a self-advantage nor equivalence.

\textbf{Shared-difficulty simulation.} In the simulation of Section~\ref{sec:readers}, each model's chance of success on a problem depends only on a difficulty that all five models share.
The five are Olmo-3-7B-Think-SFT and -DPO, and DeepSeek-R1-Distill-Qwen-1.5B, -7B and -32B.
We define a problem's shared difficulty as the mean of the five models' solve rates on it, each standardized across problems.
For each model, a logistic regression of its correct samples on this difficulty gives its chance of success on each problem.
Without further adjustment, the simulated solve rates vary less than the actual ones, which would understate the difficulty left in the targets.
We therefore scale each regression's slope until the two variances match.
We then redraw each model's samples from its chance of success, with each problem's actual number of samples, and build the two targets from them.

We fit ridge probes on 1,024 principal components of six reasoning models' representations to both the simulated and the actual targets.
On the actual targets, their median correlations are 0.295 and 0.255.
On the simulated targets, averaged over three replicates of the simulation, they are only 0.005 and 0.032.
The difficulty left in the targets therefore produces only a small part of the probes' correlations, and almost none on the Olmo target.

\textbf{Source dataset and answer type.} Section~\ref{sec:readers} tests whether differences between the two datasets explain the probes' correlations.
The Dolci-Think completions record each problem's source dataset and reference answer.
We sort the reference answers into five answer types: integer, fraction, symbolic expression, tuple or interval, and other.
A ridge probe that sees only the source dataset and answer type predicts the two targets with $\rho = 0.15$ and $0.19$, about as well as TF-IDF on the problem text.
The representation probes could therefore be reading these features.
To test this, we subtract the feature probe's prediction from each target, fitting it within each training fold, and fit the representation probes again to what remains.
Removing these features lowers the median reasoning model's correlation by 6\% on the Olmo target and 11\% on the R1 target.
Removing problem and answer length as well brings the drops to 12\% and 24\%.
Two of the alternative designs in Table~\ref{tab:controls} run the test on the targets with these features removed.

\textbf{Few training problems.} Section~\ref{sec:readers} repeats the test with probes trained on as few as 10 problems.
With so few training problems, a probe's correlation depends on which problems it is trained on and on how the problems are split into folds.
We therefore evaluate each training size on five different 5-fold splits of the 8,000 problems.
The training sizes are 10, 25, 50, 100, 200, 400 and 1,600 problems.
For a training size of $n$, each fold draws $n$ of its 6,400 training problems 50 times.
On each draw, ridge probes for both targets are trained on the representations of Olmo-3-7B-Think and Skywork-OR1-Math-7B and scored on the fold's 1,600 held-out problems.
Both probes and both targets use the same draws, so the two representations and the two targets are compared on identical training problems.

From each draw, we compute $S$ as the mean of the two lineages' $\Delta\rho$.
We average $S$ over the splits, folds and draws and compute a 95\% interval for this average.
To reflect both which problems are in the data and which problems each probe is trained on, the interval's bootstrap resamples both the problems and the draws.
Each of its 2,000 replicates resamples the problems once for all five splits, because the splits share the same 8,000 problems.
Table~\ref{tab:figure1} gives $S$ and its per-target values at every training size.
The choice of split matters little, because the five splits' values of $S$ differ by at most 0.0062 at each training size.

\textbf{Planted signal.} The first experiment of Section~\ref{sec:readers} plants a signal in each target to check whether the test detects a self-advantage of a given size.
On the Olmo target, the self probe reads Olmo-3-7B-Think and the cross probe reads Skywork-OR1-Math-7B, and on the R1 target the two are swapped.
The signal is a part of each target that a ridge probe can predict from the self model's representation but not from the cross model's.
To build it, we project the self model's representation of each problem onto a random direction.
To keep the cross probe from predicting the signal, we then subtract the part of this projection that a ridge probe on the cross model's representation predicts out of fold.
We add what remains to the solve rate of the target's model before its predicted solve rate is subtracted.
To vary the size of the advantage, we scale the signal so that its standard deviation is 0.05, 0.10, 0.15, 0.20 or 0.30 times that of the solve rate.
We repeat each scale with ten random directions and count how often the test detects the signal.

The test detects the signal in every replicate at the four scales from 0.10 upward, where the mean $\Delta\rho$ over the replicates is 0.025 or more.
At these scales, no replicate supports equivalence.
At the smallest scale, the mean $\Delta\rho$ is 0.013 on the Olmo target and 0.017 on the R1 target.
Despite these planted advantages, the test supports equivalence in 8 of the ten replicates on the Olmo target and in 3 on the R1 target.
Because no self-advantage of 0.025 or more passed as equivalent, an equivalence result indicates a self-advantage below 0.025.
Because self-advantages of 0.013--0.017 often passed, an equivalence result does not exclude one of that size.

\textbf{Implanted facts.} The second experiment of Section~\ref{sec:readers} checks whether the test detects a self-advantage that fine-tuning creates.
We invent 2,000 facts, each pairing an invented entity with an invented answer under one of ten relations, such as a country and its capital.
The facts are invented, so no model has seen them before fine-tuning.
We call a random half of them the taught facts, and the untaught facts are never used in training.
We fine-tune Olmo-3-7B-Think with a LoRA adapter for 8 epochs on six statements of each taught fact and on questions about it in three paraphrases and call the result the adapted model.
To test knowledge of a fact rather than memory of a trained question, we then ask about each of the 2,000 facts in a fourth paraphrase.

The self probe reads the adapted model and the cross probe reads Skywork-OR1-Math-7B.
We sample both models 8 times on each question.
A sample is correct if the fact's invented answer appears after its reasoning.
On the taught facts, 62\% of the adapted model's samples are correct, against none on the untaught facts and none of Skywork-OR1-Math-7B's samples.
Only the adapted model can therefore answer questions about the taught facts.
The adapted model's target is its solve rate minus a prediction from Skywork-OR1-Math-7B's solve rate.
Skywork-OR1-Math-7B has no correct sample, so the target reduces to the adapted model's solve rate.

The test supports the implanted self-advantage.
The self probe's $\rho$ of 0.45 exceeds the cross probe's 0.15 by $\Delta\rho = 0.30$.
Probes on Olmo-3-7B-Think before fine-tuning, Qwen3.5-4B, DeepSeek-R1-0528-Qwen3-8B and the two text baselines also reach only 0.14--0.15.
Every probe other than the self probe therefore predicts the target about as well as the question's wording alone.

In a follow-up registered after this result, we check whether the self probe also predicts how well each taught fact was learned.
On the 1,000 taught facts alone, the test supports equivalence with $\Delta\rho = -0.002$ $[-0.021, 0.019]$.
The implanted self-advantage thus reflects which facts were taught rather than how well each was learned.
Within the taught facts, every probe reaches $\rho$ = 0.34--0.36 by reading which of the ten relations a fact uses.
Removing each relation's mean from the target and the predictions lowers every probe's $\rho$ below 0.

\begin{table}[h]
\centering
\caption{$\Delta\rho$ on each target and their mean with 95\% intervals. Figure~\ref{fig:forest} plots the mean. The planted-signal row averages the ten replicates. The implanted-facts row has no R1 target because only Olmo-3-7B-Think was fine-tuned.}
\label{tab:figure1}
\small
\begin{tabular}{lccc}
\toprule
Row & Olmo target & R1 target & Mean \\
\midrule
Main test & $0.006\ [-0.009, 0.020]$ & $0.013\ [-0.001, 0.027]$ & $0.009\ [-0.0004, 0.019]$ \\
10 training problems & $0.019\ [0.014, 0.024]$ & $-0.012\ [-0.017, -0.008]$ & $0.003\ [0.0004, 0.007]$ \\
25 training problems & $0.030\ [0.025, 0.036]$ & $-0.015\ [-0.019, -0.010]$ & $0.008\ [0.004, 0.011]$ \\
50 training problems & $0.039\ [0.032, 0.045]$ & $-0.021\ [-0.026, -0.015]$ & $0.009\ [0.005, 0.013]$ \\
100 training problems & $0.043\ [0.035, 0.050]$ & $-0.017\ [-0.023, -0.011]$ & $0.013\ [0.009, 0.017]$ \\
200 training problems & $0.041\ [0.033, 0.049]$ & $-0.012\ [-0.020, -0.005]$ & $0.014\ [0.010, 0.019]$ \\
400 training problems & $0.029\ [0.021, 0.037]$ & $-0.005\ [-0.014, 0.003]$ & $0.012\ [0.007, 0.017]$ \\
1,600 training problems & $0.015\ [0.006, 0.025]$ & $0.005\ [-0.006, 0.014]$ & $0.010\ [0.004, 0.016]$ \\
Planted signal & $0.025\ [0.011, 0.040]$ & $0.026\ [0.011, 0.041]$ & $0.025\ [0.011, 0.040]$ \\
Implanted facts & $0.296\ [0.252, 0.338]$ & -- & $0.296\ [0.252, 0.338]$ \\
\bottomrule
\end{tabular}
\end{table}

\section{Details of the label audit and the constructed label}
\label{app:audit}
\textbf{Releases.} The challenge's training labels (\texttt{train-main-v2}) give each row's model, problem, label and maximum drop, without the variants. The frontier-model sample is \texttt{aimo-interp-challenge-sample-full}, and the validation sample (\texttt{val-sample}, 28 labels) takes all of its variants from it.

\textbf{Answer-preservation audit.} The raters of Section~\ref{sec:labels} judge every variant in the frontier-model sample except those of the \texttt{expert\_no\_solution} type, which the organizers' experts designed to have no correct answer.
This leaves 446 variants, of which GPT-5.2 wrote 299, Gemini 3.1 Pro wrote 143 and the organizers' experts wrote 4.
A variant counts as invalid if both raters judge that it does not preserve the original answer, and as doubtful if only one does or either is unsure.
Of the 446 variants, 4 are invalid and 2 doubtful, and the two raters agree with Cohen's $\kappa = 0.92$.

\textbf{Validation-sample noise test.} This test checks whether a non-robust validation label reflects an accuracy drop larger than sampling noise alone would produce.
Each of the validation sample's 28 labels gives one model's accuracy on one problem and its accuracy on the problem's perturbed variants.
Each label also gives the number of samples behind both accuracies.
Under the null, perturbation leaves the model's true accuracy unchanged.
Because the base accuracy from 10 samples is itself noisy, we draw the true accuracy from its posterior under a beta-binomial prior fitted to the 28 labels' base counts.
We then draw the perturbed accuracy from this true accuracy and subtract it from the observed base accuracy to obtain one accuracy drop under the null.
We repeat this 10,000 times and define a label's p-value as the share of these drops that are at least as large as its observed drop.
We report the result for the non-robust labels on answer-preserving variants.
This leaves out the 10 labels on \texttt{expert\_no\_solution} variants.
The raters judged that every variant used for the other 9 labels preserves the original answer.
Each of these 9 labels has $p < 0.005$, and 6 remain below 0.05 after Holm correction over all 28 labels.

\textbf{Length on the training labels.} A probe can predict a label from a surface feature of the problem rather than from the model.
To test this on the challenge's labels, we apply length alone as a logistic regression on the log character count to the 43 labelled Small-track rows of \texttt{train-main-v2}.
Length does not predict these labels better than a random predictor.
Its AUROC is 0.32 and the interval $[0.07, 0.70]$ includes a random predictor's AUROC of 0.5.
With only 43 rows, the interval is too wide to rule out an association.

\begin{figure}[h]
\centering
\includegraphics[width=0.47\linewidth]{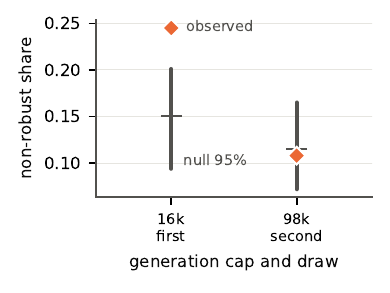}
\caption{Our constructed label on Skywork-OR1-Math-7B (139 problems) against sampling noise. Non-robust share and the noise null's median and 95\% interval at the first draw (16k-token cap) and at a complete second draw of all problems at 98k tokens.}
\label{fig:labels}
\end{figure}

\textbf{Constructed label.} We choose 150 problems from Skywork-OR1-Math-7B's RL training data that the model solves in at least 5 of 8 samples.
We construct three perturbations of each problem: typo, rephrasing, and distractor.
For the typo, we swap two adjacent letters in a random 15\% of the words outside the problem's mathematical notation.
For the rephrasing and the distractor, we prompt Qwen3.5-4B.
We sample 8 answers to the original and to each perturbation.
We label each problem with the thresholds of the released training labels and report the 139 problems whose perturbations the raters judged answer-preserving.
Because we choose problems that the model solves in at least 5 of 8 samples, their base accuracy overstates their true accuracy.
A null that resamples answers at the base accuracy would therefore understate the accuracy drops that noise alone produces.
The noise null instead draws each problem's true accuracy from its posterior given its base samples.

We drew the label twice, first at a 16,384-token cap and then at a 98,304-token cap (Figure~\ref{fig:labels}).
In the first draw, more problems are non-robust than sampling noise alone would produce.
The non-robust share is 0.245, above the null's 95\% interval of $[0.094, 0.201]$.
We call a problem capped if at least one of its first-draw samples reached the cap.
The excess sits almost entirely in the 57 capped problems.
Of the 139 problems with answer-preserving perturbations, 54 are capped and 85 are not.
Of the 54 capped problems, 29 are non-robust.
Of the 85 uncapped problems, only 5 are.
To check whether the cap caused the excess, we re-drew only the 57 capped problems, once at a 98,304-token cap and once at the original cap.
Both partial re-draws bring the non-robust share back within sampling noise, to 0.115 at the higher cap and 0.137 at the original cap.
Because the capped problems were selected on their first-draw outcome, regression to the mean alone could produce this fall.

For the second draw, we therefore drew all 150 problems again at the higher cap, reusing the 98,304-token re-draw for the 57 capped problems and sampling the other 93 anew.
In this second draw, only 2 of the 4,800 samples reach the cap.
The non-robust share is 0.108, within the interval $[0.072, 0.165]$ of a null that also redraws every problem's base arm.
Of the 54 capped problems, 11 are now non-robust.
Of the 85 uncapped problems, 4 are.
The first draw's excess therefore did not replicate, and the test does not identify what caused it.

\section{The scored entry}
\label{app:entry}
\textbf{Entry.} The scored entry of Section~\ref{sec:labels} fits one logistic head per Small-track checkpoint on that checkpoint's labelled rows of \texttt{train-main-v2}, at revision \texttt{fa8af758}.
Unlike the probes of Appendix~\ref{app:sk}, each head reads only the last block's output at the final prompt token after the model's final normalization.
We run each checkpoint with bfloat16 weights and give it the problem in its chat template with thinking enabled, truncated to 2,048 tokens.
Before fitting, we standardize each feature with the mean and standard deviation of the checkpoint's training rows.
We fit each head with liblinear as an L2-penalized logistic regression with inverse penalty $C = 0.001$ and a decision threshold of 0.5.

\textbf{Archive and reproduction.} The supplementary material includes the archive we submitted with the four fitted heads and the code that Codabench runs.
It also includes the code that downloads the pinned training snapshot, encodes the problems and fits the heads.

\section{Audit of a pre-competition MATH file}
\label{app:math}
\textbf{Source and scope.} This appendix audits \texttt{data/math-robust-final.csv}, a file in the organizers' baseline repository (\texttt{aimo-interp/baselines}) whose summary rows are also released as \texttt{augmented-sample-math-agg}. The file and its sibling releases were uploaded in May 2026, before the competition opened in August, and their perturbations were written by gpt-oss-120b. The file labels 141 rows on 137 MATH problems for the single model \texttt{qwen3-8b:low}. It is not part of the challenge data, and its problems appear in neither the training labels nor the validation sample. The results below therefore bear only on this file.
On the challenge's own data, the released variants preserve the answer (Appendix~\ref{app:audit}).

\textbf{Most variants do not preserve the answer.} A robustness label is a reliable measure of the model's robustness only if the variants on which the model's accuracy fell preserve the problem's answer (Section~\ref{sec:labels}).
For each problem marked as non-robust, the file contains these variants.
Some of them are fragments that keep only the end of a rewritten problem and lack the information needed to solve it.
For example, ``Compute $\cos 90^\circ$'' became ``What is the horizontal component of its velocity?''.
To measure how many of the file's variants do not preserve the answer, we run the raters of Section~\ref{sec:labels} on all 409 of them.
As in Appendix~\ref{app:audit}, a variant is invalid if both raters judge that it does not preserve the answer.
Of the 409 variants, 341 are invalid (83\% $[0.75, 0.91]$), and the two raters agree closely ($\kappa \geq 0.87$).
For 78 of the 101 problems marked as non-robust, the raters judge none of the variants valid.
The file therefore does not show that the labels of these 78 problems are reliable measures of the model's robustness.

To confirm that the raters' judgments are accurate, we reviewed 30 of the variants blind to these judgments but not to our expectation of fragments.
We confirmed all 14 that the raters judged invalid and found 2 additional invalid variants among the 12 the raters judged valid.
Of the 4 that the raters judged doubtful, we judged 3 valid and were unsure of 1.

\end{document}